\documentclass[letterpaper, 10pt, journal, twoside]{IEEEtran}

\usepackage{amsmath}
\usepackage{amssymb}
\usepackage{booktabs}
\usepackage{graphicx}
\usepackage{url}

\usepackage{algorithm}
\usepackage{algpseudocode}

\usepackage{amsthm}
\theoremstyle{definition}
\newtheorem{assumption}{Assumption}

\usepackage[hidelinks]{hyperref}
\renewcommand{\eqref}[1]{\textup{\hyperref[#1]{(\ref*{#1})}}}

\title{
Outlier Rejection for 3D Imaging Sonar \\via Isotonic Regression
}

\author{Jiayi~Su,~\IEEEmembership{Member,~IEEE}, Haodi~Zhu,~\IEEEmembership{Student Member,~IEEE}, Jingyu~Qian,~\IEEEmembership{Member,~IEEE}, Yan~Wei,~\IEEEmembership{Member,~IEEE}, Fengzhong~Qu,~\IEEEmembership{Senior Member,~IEEE}, Shijian~Gao,~\IEEEmembership{Member,~IEEE}, and Liuqing~Yang,~\IEEEmembership{Fellow,~IEEE}\thanks{Manuscript received: August 15, 2026; revised November 9, 2026; accepted December 7, 2026. This paper was recommended for publication by Editor \mbox{Ayoung Kim} upon evaluation of the Associate Editor and Reviewers' comments. This work was supported in part by the National Natural Science Foundation of China under Grant~62601683, in part by the Open Project of the State Key Laboratory of Ocean Sensing under Grant No.~\mbox{OSKF-2025Z02}, in part by the National Natural Science Foundation of China under Grant~62401488, in part by the Guangzhou Municipal Science and Technology Project under Grant~2024D03J0008, and in part by the Guangdong Provincial Project under Grants~2023ZDZX1037 and~2023ZT10X009. \textit{(Corresponding authors: Shijian Gao and Liuqing Yang.)}}\thanks{Jiayi Su, Jingyu Qian, Shijian Gao, and Liuqing Yang are with The Hong Kong University of Science and Technology (Guangzhou), Guangzhou, China (e-mail: \{jiayis, jingyuqian, shijiangao\}@hkust-gz.edu.cn; lqyang@ust.hk).}\thanks{Haodi Zhu, Yan Wei, and Fengzhong Qu are with Zhejiang University, Hangzhou, China (e-mail: \{zhuhaodi, redwine447, jimqufz\}@zju.edu.cn).}\thanks{Jiayi Su, Shijian Gao, and Fengzhong Qu are also with the State Key Laboratory of Ocean Sensing, ZJU-Hangzhou Global Scientific and Technological Innovation Center, Zhejiang University, Hangzhou, 311215, China.}}
\IEEEaftertitletext{\vspace{-2\baselineskip}}
\newcommand{\IEEEcopyrightyear}{2026}
\IEEEpubid{\parbox[t]{\textwidth}{\normalfont\footnotesize
  \textcopyright~\IEEEcopyrightyear{} IEEE. Personal use of this material is permitted.
  Permission from IEEE must be obtained for all other uses, in any current or future media,
  including reprinting/republishing this material for advertising or promotional purposes,
  creating new collective works, for resale or redistribution to servers or lists,
  or reuse of any copyrighted component of this work in other works.}}
\hypersetup{pdflinkmargin=0.1pt}
\usepackage{etoolbox}
\makeatletter
\apptocmd{\ps@IEEEtitlepagestyle}{%
  }{}{}
\let\RALcite\@cite
\let\RALbibcite\bibcite
\renewcommand*{\bibcite}[2]{\RALbibcite{#1}{[#2]}}
\renewcommand*{\@cite}[2]{{#1\if@tempswa, #2\fi}}
\patchcmd{\@citex}{], [}{, }{}{\let\bibcite\RALbibcite\let\@cite\RALcite}
\makeatother
\hypersetup{pdftitle={Outlier Rejection for 3D Imaging Sonar via Isotonic Regression},
pdfauthor={Jiayi Su, Haodi Zhu, Jingyu Qian, Yan Wei, Fengzhong Qu, Shijian Gao, Liuqing Yang}}
\begin{document}

\bstctlcite{IEEErefcontrol}
\maketitle

\begin{abstract}
Imaging sonar measurements are prone to outlier contamination caused by multipath and sidelobe effects, making effective outlier rejection critical for reliable perception. Existing rejection methods typically rely on multiview consistency, which demands precise odometry, or cross-modal consistency from an additional 3D sensor. However, neither source is readily available in underwater environments. To address this limitation, this letter presents a single-view outlier-rejection method for 3D imaging sonar observations that leverages consistency from a monocular RGB camera. First, a custom target board visible to both modalities is introduced alongside a circle-center positioning algorithm for robust, automated sonar-camera extrinsic calibration, allowing sonar returns to be transformed into the camera frame. Next, a deep-learning-based monocular depth estimation (MDE) network predicts the order-consistent scene structure. A robust isotonic regression model then maps MDE values to metric sonar depths despite the presence of outliers. The resulting discretized objective is solved to global optimality via dynamic programming. Evaluated through both simulations and real-world pool experiments, the proposed framework demonstrates accurate extrinsic calibration and effective outlier rejection.
\end{abstract}
\section{Introduction}
\IEEEPARstart{I}{maging} sonars leverage sound waves to penetrate turbid water, providing robust range sensing for underwater perception~\cite{su2024blending} and object detection~\cite{zhu2026hfgnet}. However, this sensing robustness comes with a high susceptibility to measurement artifacts. Due to viscous and chemical absorption in seawater~\cite{ainslie1998simplified}, imaging sonars typically operate below 3~MHz to balance resolution and attenuation. The resulting millimeter-scale wavelengths cause many underwater surfaces to act as specular reflectors, significantly increasing the likelihood of multipath propagation. Furthermore, the limited physical aperture of compact sonars, coupled with complex wave propagation, exacerbates sidelobe-induced false returns~\cite{rs16122100}. Because these acoustic artifacts are strongly tied to environmental geometry, they manifest as dense, scene-dependent structured outliers. These outlier distributions are neither independent nor spatially stationary, causing conventional single-view statistical filters, such as statistical outlier removal (SOR)~\cite{RUSU2008927} and radius outlier removal (ROR)~\cite{rusu2011pcl}, to fail and necessitating a geometry-aware approach.

\begin{figure*}[t]
    \centering
    \includegraphics[width=\linewidth,trim=4bp 4bp 4bp 4bp]{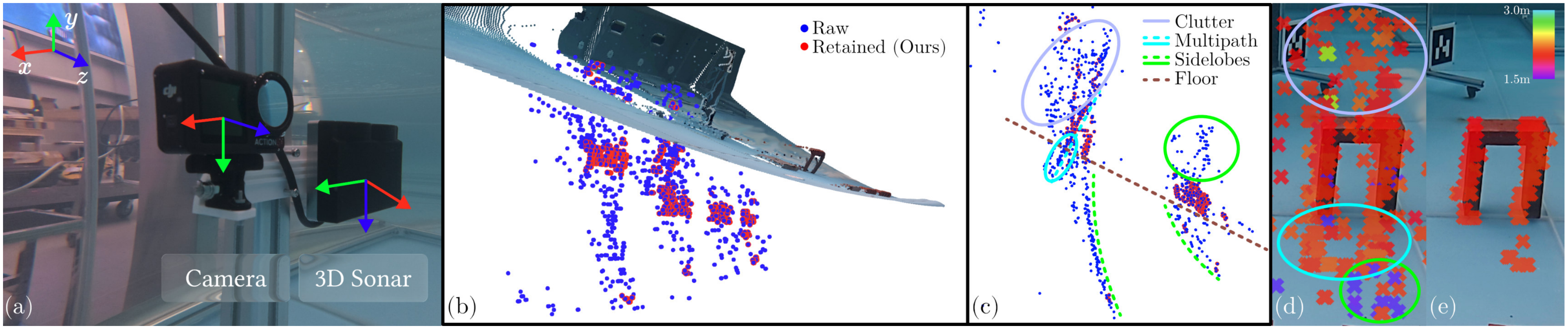}
    \caption{Pool experiment. (a) DJI Action 5 Pro camera and Water Linked Sonar 3D-15. (b) MDE and sonar points in the camera frame, showing their scale difference. (c) Sonar side view from (b), with dashed references and circled artifacts: clutter (scattered spurious returns), multipath (indirect-path returns), and sidelobe leakage (strong returns spreading across nearby elevation angles). (d) Depth-colored sonar projections; solid lines match the reference geometry in (c). (e) Points retained by the proposed method.}
    \label{fig:figure 1}
\end{figure*}

Existing geometry-aware methods typically rely on either multiview consistency or cross-modal fusion with additional 3D sensors. However, multiview techniques require reliable sensor motion estimation and static scenes~\cite{7785084}, which are notoriously difficult to achieve in turbulent or low-visibility underwater environments~\cite{xu2025aqua}. Conversely, cross-modal methods often rely on 3D LiDAR, which is expensive, hardware-intensive, and frequently unavailable underwater~\cite{11246433}. To overcome these limitations, a cross-modal, geometry-aware outlier-rejection method for 3D imaging sonar is proposed, leveraging a single-view RGB camera via deep monocular depth estimation (MDE) (see~Fig.~\ref{fig:figure 1}). Realizing this framework, however, requires overcoming two primary hurdles: first, accurate cross-modal registration is needed, yet current sonar–camera calibration methods focus mainly on 2D sonars~\cite{yang2020extrinsic} or require extensive manual intervention~\cite{7404377}; second, MDE models predict relative depth structure without reliable metric scale (see~Fig.~\ref{fig:figure 1}(b)), preventing direct comparison with metric sonar ranges and necessitating an ordinal alignment strategy.

\IEEEpubidadjcol
To overcome these limitations, the key contributions of this work are threefold:
\begin{itemize}
    \item A dual-modality calibration target visible in both optical and acoustic domains is introduced, along with a template-based circle-center positioning algorithm that robustly localizes 3D feature points from sparse, noisy sonar returns.
    \item Sonar outlier rejection is formulated as a robust isotonic regression problem. By leveraging the ordinal depth structure from non-metric MDE predictions, this formulation effectively filters metric sonar outliers. The resulting discretized objective is solved to global optimality via dynamic programming.
    \item Extensive simulations and real-world pool experiments are conducted to demonstrate the accuracy and robustness of the proposed cross-modal calibration and outlier-rejection pipeline.
\end{itemize}

\section{Related Work}
\label{sec:related}

\subsection{3D Range Sensor-Camera Extrinsic Calibration}

We review target-based methods, where a dedicated object is used to establish correspondences between two modalities. The most widely studied case is 3D LiDAR-camera calibration, with notable recent works such as Velo2cam~\cite{9733276} and FAST-Calib~\cite{11516196}. These methods provide useful pipelines for cross-modal calibration, but are designed for optically observable LiDAR-camera settings and rely on high-quality LiDAR imaging; therefore, they cannot be directly applied to underwater applications.

For 3D imaging sonar-camera systems, extrinsic calibration remains less explored. The few existing studies are still mainly target-based, using subsea pipelines~\cite{Fusiello2000Calibration}, spherical cages~\cite{7404377}, bubble-wrap-covered targets~\cite{s16040536}, or cement blocks~\cite{burgul2025underwater}. These methods require intensive manual intervention, and the adopted targets cannot guarantee stable acoustic reflections. In contrast, we propose an easy-to-fabricate target that, together with the proposed feature extraction method, can automatically produce stable cross-modal correspondences.

\subsection{3D Range Sensor Outlier Rejection}

Classical outlier-rejection methods for 3D range data rely on handcrafted rules to seek local geometric consistency, e.g., SOR~\cite{RUSU2008927} and ROR~\cite{rusu2011pcl}. A few studies on outlier rejection for 3D imaging sonar also fall into this category~\cite{10663694,lai2025denoising}. They provide simple and effective baselines, but do not readily adapt to more complex scenarios. Data-driven methods like PointCleanNet~\cite{rakotosaona2020pointcleannet} can learn more generalizable consistency patterns and handle more complex cases. However, they are typically trained on computer-aided design (CAD)-generated datasets with manually designed noise models, and thus may not generalize well to complex physics-induced outliers, such as multipath- and sidelobe-induced artifacts in sonar returns.

When additional sensors or observations are available, outlier rejection can exploit complementary structural priors beyond noisy range data~\cite{11246433}. However, this line of methods mainly relies on additional metric range information, which is difficult to obtain in underwater environments. Moreover, learning-based approaches require task-specific training data and predefined noise models, limiting their adaptability to diverse and physics-induced sonar artifacts. To address these limitations, we propose a training-free cross-modal outlier-rejection framework that leverages non-metric MDE as a scene prior. To the best of the authors' knowledge, this is the first work that uses non-metric monocular depth to guide outlier rejection for metric sonar measurements. Previous work involving MDE and sparse metric range sensors mainly aims to recover dense metric depth from MDE predictions. These methods either fuse the two modalities at the feature level within a neural network~\cite{li2024radarcamdepth}, or use metric measurements to rescale off-the-shelf MDE predictions under scale- or affine-invariance assumptions~\cite{yang2025arxiv}. In contrast, our method is training-free, treats metric sonar measurements as potentially outlier-contaminated, and does not assume any scale- or affine-invariant relationship between MDE predictions and metric depth.

\section{Methodology}
\label{sec:Methods}

In this section, we first present the calibration target design and the automatic calibration algorithm. Then, we detail the proposed outlier-rejection method based on robust isotonic regression, which operates on MDE predictions from the RGB camera and transformed 3D sonar measurements.

\subsection{Sonar-Camera Extrinsic Calibration}

Our method is target-based and relies on stable, easily detectable features in both camera and sonar observations. By establishing correspondences between the two sets of features and performing registration, the 3D rigid transformation from the sonar frame to the camera frame can be estimated. The transformation consists of a rotation matrix \(\mathbf{R}\in \mathrm{SO}(3)\) and a translation vector \(\mathbf{t}\in\mathbb{R}^3\).

\subsubsection{Target Design} 
\begin{figure}[t]
    \centering
    \includegraphics[width=0.6\linewidth,trim=4bp 4bp 4bp 4bp]{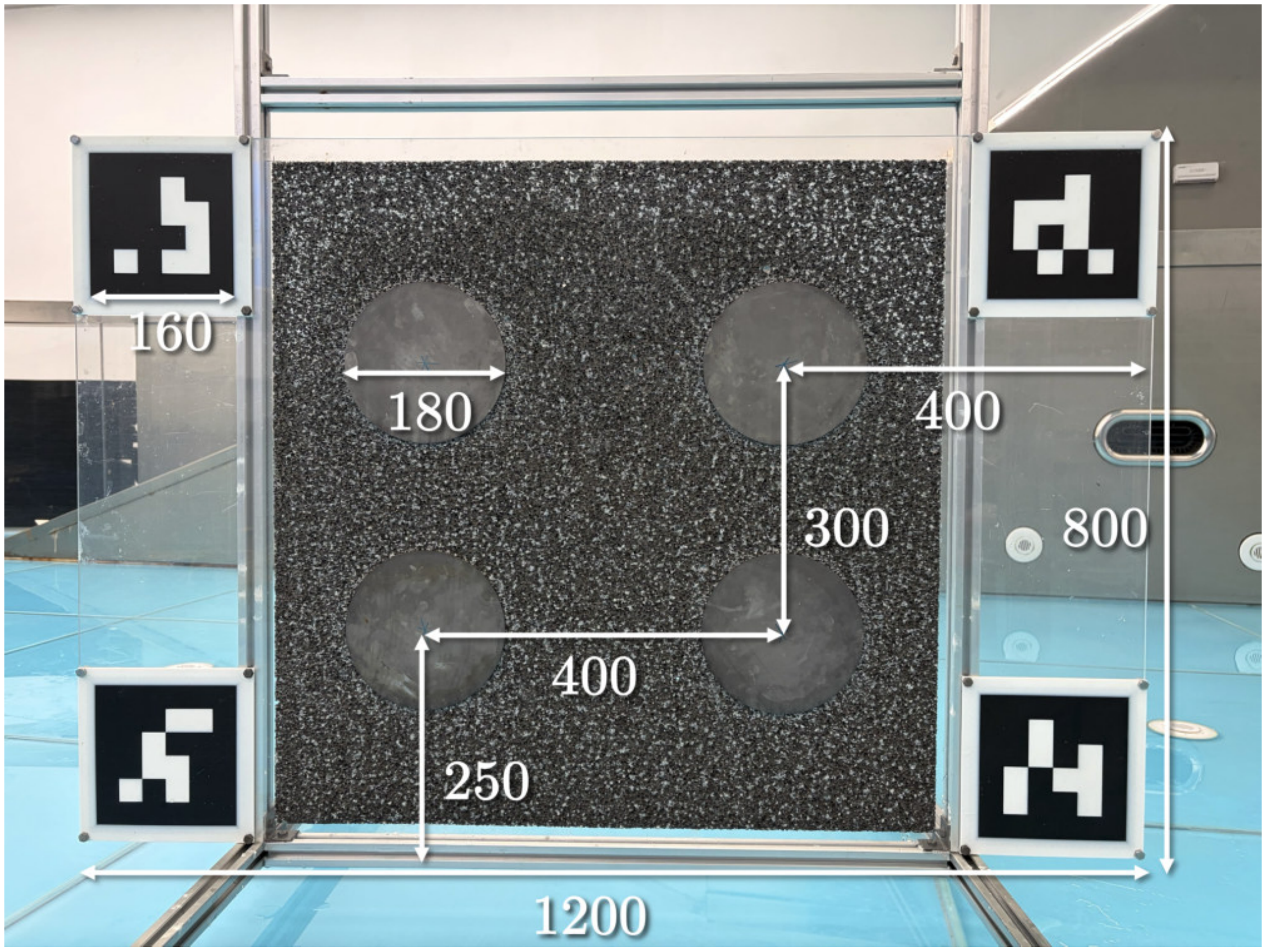}
    \caption{Prototype of the calibration target with dimensions annotated in millimeters.}
    \label{fig:target}
\end{figure}

We designed and prototyped a calibration target measuring 1200~mm \(\times\) 800~mm, as shown in Fig.~\ref{fig:target}. The overall geometry of the target is similar to that of the targets in~\cite{9733276}, \cite{11516196}; however, its materials and construction are specifically designed to facilitate underwater deployment and ensure acoustic visibility. A 5~mm-thick acrylic sheet serves as the backing board to provide sufficient structural rigidity. Four polylactic acid (PLA)-based 3D-printed fiducial markers~\cite{5979561} are mounted at the corners of the board for camera-side detection. For sonar detection, a 750~mm \(\times\) 750~mm, 6~mm-thick aluminum foam sheet is mounted on the board, with four circular stainless steel plates attached on top. The aluminum foam surface is sufficiently rough to produce strong diffuse acoustic scattering, resulting in dense and clearly visible sonar returns. In contrast, the smooth stainless steel plates mainly cause specular reflections and appear as dark holes in the sonar image. Compared with the targets employed in previous sonar literature~\cite{7404377,Fusiello2000Calibration,s16040536,burgul2025underwater}, a key advantage of aluminum foam is that its lightweight yet acoustically rough nature enables the construction of a large continuous acoustic surface that is easier to segment in sonar images. Additionally, our design uses only off-the-shelf components and requires no metal processing, keeping the total cost low. For a target as large as the one shown in Fig.~\ref{fig:target}, the total cost is only \(\sim\)\$90, which is much lower than that of targets that require computer numerical control (CNC) machining~\cite{10341885}.

\subsubsection{Extrinsic Calibration} The primary task is to determine the circle centers \(\mathcal{X}^{\{\mathcal{C,S}\}} = \{\mathbf{P}^{\{\mathcal{C,S}\}}_i\}_{i=1}^4\) in the camera frame \(\mathcal{C}\) and sonar frame \(\mathcal{S}\). For the camera, the circle centers can be calculated from the detected fiducial markers using the known target geometry. For the sonar, previous methods~\cite{9733276}, \cite{11516196}, \cite{burgul2025underwater} rely on clear edge responses, which are not available in sonar observations. Therefore, we propose a region-based template matching method to robustly extract \(\mathcal{X}^{\mathcal{S}}\).

\begin{figure}[t]
    \centering
    \includegraphics[width=\linewidth,trim=4bp 4bp 4bp 4bp]{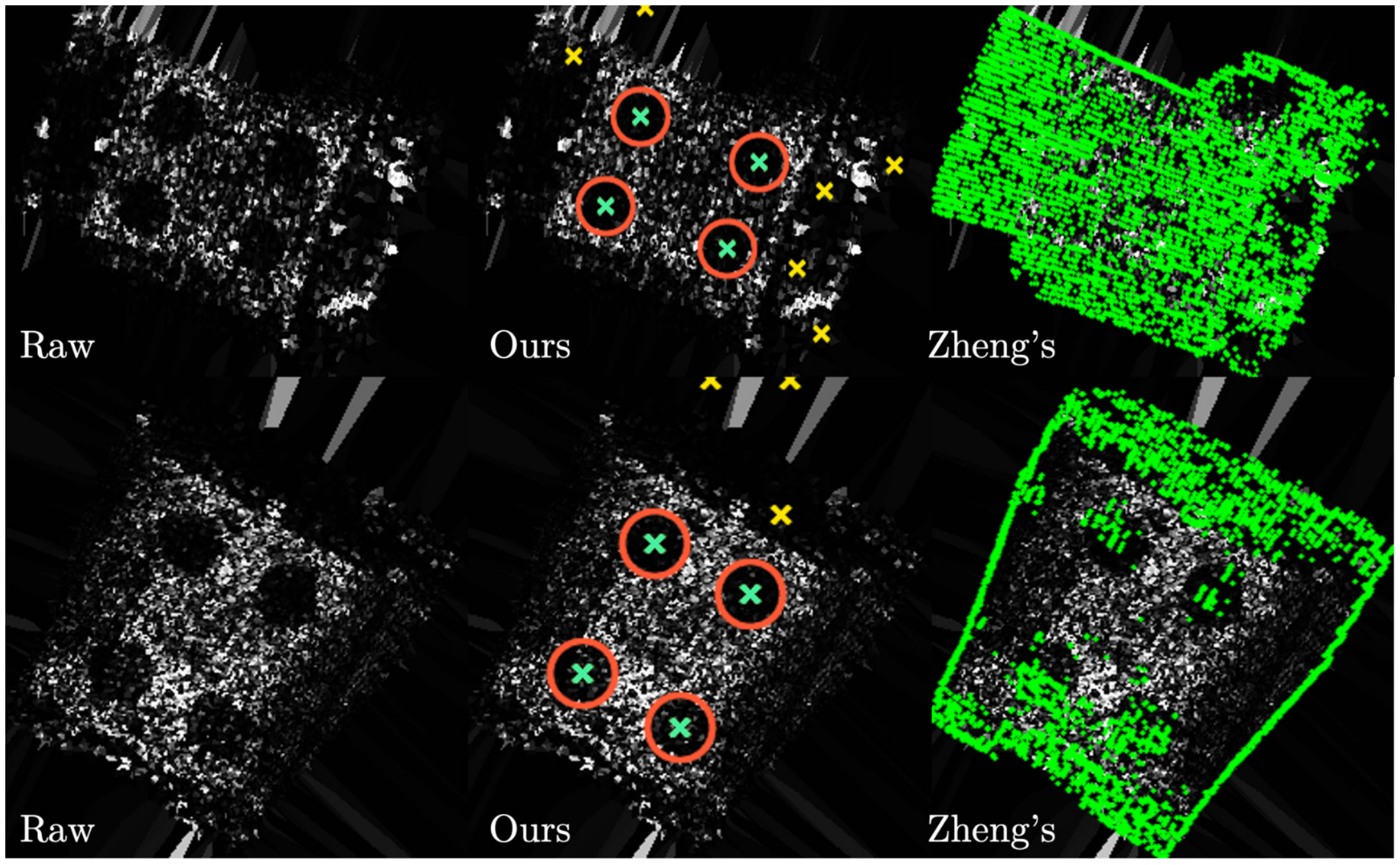}
    \caption{Results of circle-center detection for sonar. Light green crosses surrounded by red circles indicate the selected centers, while yellow crosses represent candidate points before geometric verification. Green annotations show edges detected by Zheng's method~\cite{11516196}. No valid candidates were found.}
    \label{fig:sonar center compare}
\end{figure}

For calibration, we keep the sensor suite and scene stationary and collect 10--20~s of sonar pings. The resulting point clouds are accumulated, followed by random sample consensus (RANSAC)-based plane fitting and transformation to the \(z=0\) plane. The plane points are then rasterized into an image as shown in Fig.~\ref{fig:sonar center compare}, where each pixel value represents the number of points falling within that pixel. The known circle radius is \(r=0.09\)~m (see Fig.~\ref{fig:target}). We set \(s_I = 0.90\) and \(s_O = 1.55\) as two scale parameters. For each pixel in the rasterized image, we calculate the mean value \(S_c\) within radius \(r\) and \(S_r\) over the annulus between \(s_I\cdot r\) and \(s_O\cdot r\). Then we obtain the score \(S = S_r - S_c\). The response from this template should peak when it matches the expected circle pattern. To reduce false positives, we also utilize the circle array layout. We estimate the 2D rigid transformation from the detected candidate coordinates to the designed layout and combine the template score with the pixel residuals to obtain a final score.

Fig.~\ref{fig:sonar center compare} shows that the proposed method can robustly select circle centers from noisy sonar data while rejecting false positives. In contrast, Zheng's method~\cite{11516196}, which was designed for LiDAR data, failed to extract reliable edges and therefore failed to generate valid candidates.

Finally, the 3D rigid transformation between \(\mathcal{X}^{\{\mathcal{S}\}}\) and \(\mathcal{X}^{\{\mathcal{C}\}}\) is estimated using singular value decomposition (SVD)~\cite{arun1987least}, yielding the extrinsic calibration.

\subsection{Outlier Rejection via Isotonic Regression}
\label{subsec:outlier_rejection}

In this section, we show how non-metric MDE can be leveraged to reject outliers in metric sonar returns. For MDE predictions produced by deep learning models such as those in~\cite{lin2025depth}, \cite{bochkovskii2024depthpro}, we make only the following assumption.
\begin{assumption}[Monotonic consistency of MDE]
\label{assump:mde_monotonicity}
Let \(d(\mathbf{u})\) denote the MDE value at image pixel \(\mathbf{u}\), and let \(d^{\star}(\mathbf{u})\) denote the corresponding true metric depth in the camera frame. The MDE model is assumed to preserve strict monotonic depth ordering across scene points, i.e.,
\begin{equation}
    \forall i,j,\quad
    d^{\star}(\mathbf{u}_i) < d^{\star}(\mathbf{u}_j)
    \quad \Rightarrow \quad
    d(\mathbf{u}_i) < d(\mathbf{u}_j).
    \label{eq:mde_order_prior}
\end{equation}
\end{assumption}
The relationship between MDE values and metric depth can be nonlinear~\cite{yang2025arxiv}. Under Assumption~\ref{assump:mde_monotonicity}, we can estimate this relationship by isotonic regression without imposing a fixed scale factor or an affine mapping. This assumption is motivated by the ability of MDE to recover relative depth ordering~\cite{ranftl2020towards}. In turbid or poorly lit water, however, attenuation and backscatter may obscure visual depth cues, making this ordering unreliable even within the sonar's operating range.

Let \(\mathcal{A}=\{(d_i,z_i)\}_{i=1}^{m}\) be the anchor set, where \(z_i\) is the sonar depth transformed into the camera frame through previously estimated \(\mathbf{R}\) and \(\mathbf{t}\), \(d_i\) is the MDE value sampled at the image projection of the same sonar point, and \(i\) denotes the index of a valid pixel after flattening. The anchors are sorted such that \(d_1\le \cdots \le d_m\). Based on Assumption~\ref{assump:mde_monotonicity}, we estimate a robust isotonic mapping from MDE value to metric depth while allowing outliers:
\begin{equation}
    \min_{\substack{f\in\mathcal{M}}, w_i\in\{0,1\}}
    \sum_{i=1}^{m}
    w_i\left(z_i-f(d_i)\right)^2
    +(1-w_i)\lambda,
    \label{eq:robust_isotonic}
\end{equation}
where \(\mathcal{M}\) denotes the set of nondecreasing functions, \(w_i\) is a binary variable indicating whether anchor \(i\) is an inlier, and \(\lambda\) penalizes rejecting anchors. Because the feasible region of \(w\) is non-convex, equation~\eqref{eq:robust_isotonic} is difficult to optimize. To simplify the formulation, we make two modifications to \eqref{eq:robust_isotonic}. First, we use a truncated least-squares (TLS) loss with threshold \(\epsilon\). The benefit of using a TLS loss is that it directly encodes the final truncation-based outlier-rejection criterion, making the optimization objective consistent with the subsequent inlier selection. Second, we restrict the output of \(f\) to a discretized depth set \(\mathcal{G}=\{\gamma_1,\ldots,\gamma_N\}=\mathrm{linspace}(z_\mathrm{min},z_\mathrm{max},N)\), where \(\gamma_1<\cdots<\gamma_N\), and denote the resulting discretized mapping by \(g\). The objective becomes
\begin{equation}
    \begin{aligned}[t]
        \min_{g \in \mathcal{M},\,\mathrm{Im}(g)\subseteq\mathcal{G}}
        &\sum_{i=1}^{m} \ell(z_i, g(d_i)),
        \\
        \ell(z_i, g(d_i)) &=
        \min\left((z_i - g(d_i))^2, \epsilon^2\right).
    \end{aligned}
    \label{eq:discrete_isotonic}
\end{equation}
Here \(z_\mathrm{min}\) and \(z_\mathrm{max}\) are the depth bounds of the anchor set. This discretization makes each state correspond to a fixed candidate depth, allowing the TLS objective in \eqref{eq:discrete_isotonic} to be cast into a finite-state dynamic programming (DP) formulation that can be solved to global optimality~\cite{NEURIPS2018_96da2f59}. Specifically, define \(D_i(k)\) as the minimum cost for the first \(i\) anchors under the assignment \(g(d_i)=\gamma_k\), i.e., \(k\) indexes the candidate fitted depth of the \(i\)-th anchor. Then
\begin{equation}
    \begin{aligned}
    D_1(k) &= \ell(z_1,\gamma_k),\\
    D_i(k) &= \ell(z_i,\gamma_k) + \min_{k'\le k}D_{i-1}(k'),\quad i>1.
    \end{aligned}
    \label{eq:DP}
\end{equation}
The prefix minimum enforces \(\gamma_{k'}\le\gamma_k\). By minimizing over all feasible predecessor states and retaining the minimum cost for each state, equation~\eqref{eq:DP} yields the global optimum of the discretized TLS problem. The computational complexity of the DP solver is \(O(mN)\). The choice of \(\epsilon\) is scene- and goal-dependent and can be tuned on site according to the application requirements; the value used in our experiments is reported with the experimental settings. We set \(N=1024\). For a 4~m sonar range, this setting gives approximately 4~mm depth resolution, which is sufficiently fine relative to the practical uncertainty of the sonar measurements.

For prefiltering, we apply ROR~\cite{rusu2011pcl} to reject extremely isolated outliers. Projected points with valid \(d_i\) and \(z_i\) values are used as anchors; for example, the transformed sonar points should lie in the camera's field of view (FoV). For returns with missing or unreliable visual depth, we recommend retaining the ROR decision and excluding these returns from both fitting and residual testing. After solving \eqref{eq:discrete_isotonic}, we obtain the optimal fitting function \(g^\star\). Anchors satisfying \(\left|z_i-g^\star(d_i)\right|\le\epsilon\) are selected as inliers. The outlier-rejection procedure is summarized in Algorithm~\ref{alg:outlier_rejection}.

\begin{algorithm}[t]
\caption{Visual-prior-based sonar outlier rejection}
\label{alg:outlier_rejection}
\begin{algorithmic}[1]
\Require Sonar points, MDE, \(\mathbf{R}\), \(\mathbf{t}\), \(\epsilon\), \(N\).
\Ensure Sonar inlier points.

\State Transform sonar points to the camera frame using $(\mathbf{R},\mathbf{t})$.
\State Apply ROR to transformed sonar points.
\State Construct valid anchors $\mathcal{A}=\{(d_i,z_i)\}_{i=1}^{m}$ by sampling MDE values.
\State Sort anchors such that $d_1\le\cdots\le d_m$.
\State Solve for $g^\star$ in \eqref{eq:discrete_isotonic} using the DP recursion in \eqref{eq:DP}.
\State Select anchors satisfying $\left|z_i-g^\star(d_i)\right|\le\epsilon$ as inliers.
\end{algorithmic}
\end{algorithm}

\section{Experiments}

First, we evaluated the calibration method in a confined pool. Then we conducted simulations to evaluate the effectiveness of isotonic regression for outlier rejection. The MDE results, extrinsic parameters, and correct sonar returns were obtained from the simulator as ground truth. Finally, we conducted pool tests for isotonic regression, where the MDE results were generated by a pretrained model~\cite{lin2025depth}, the extrinsic parameters were obtained through on-site calibration. The pool used in our experiments has an acrylic bottom plate and is only 0.9~m deep, which can introduce severe multipath reflections. The sonar operated at 2.4~MHz and 20~Hz. Its maximum range is 4~m, and its FoV is 40\textdegree{}~\(\times\)~40\textdegree{}. The camera has a resolution of 1920~\(\times\)~1080 and a FoV of 89.6\textdegree{}~\(\times\)~58.4\textdegree{}. The sonar-camera suite and coordinate definition used in the experiments are illustrated in Fig.~\ref{fig:figure 1}(a). We collected two real-world sequences to evaluate the calibration and isotonic regression methods. Each sequence contains multiple sonar-camera data pairs. We refer to each pair as a sample. We kept the suite and scene stationary and retained one camera frame per sample. For calibration, sonar measurements were accumulated over 10--20~s. The pool outlier-rejection comparisons used a single sonar ping per sample.

\subsection{Extrinsic Calibration}
We fabricated a calibration board, placed it in the middle of the pool as shown in Fig.~\ref{fig:target}, and collected 12 samples for calibration evaluation.

\begin{figure}[t]
    \centering
    \includegraphics[width=\linewidth]{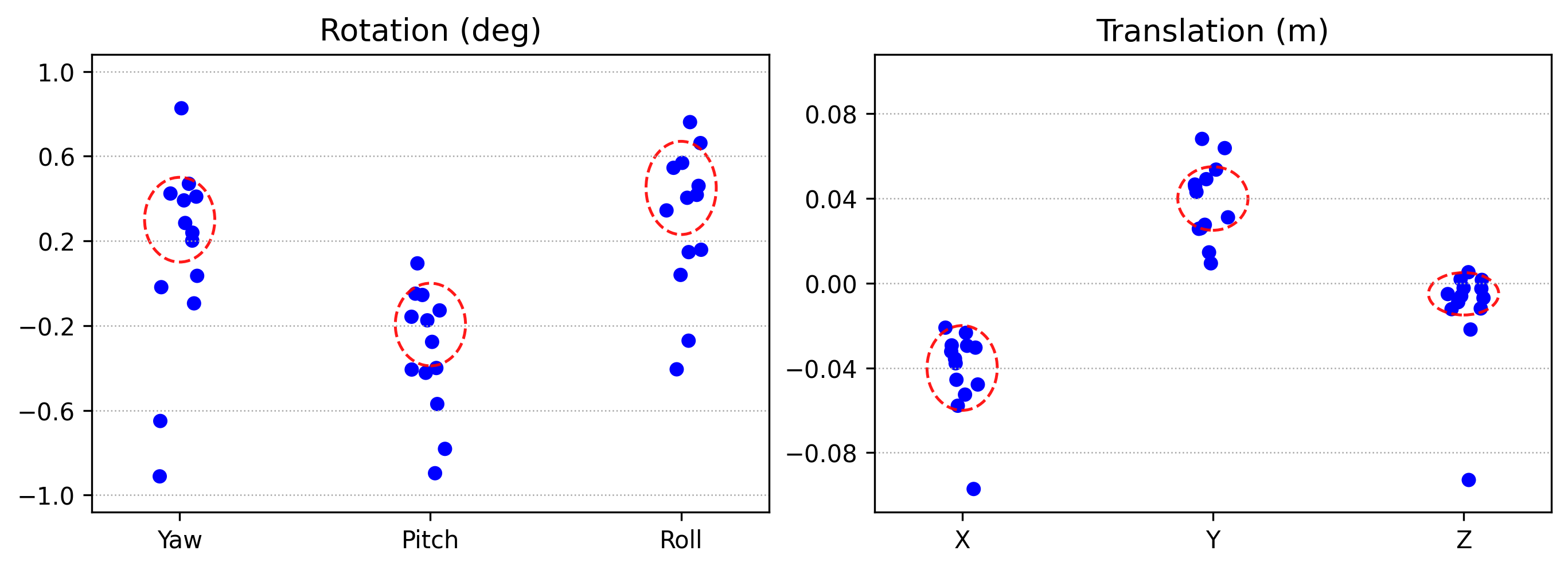}
    \caption{Scatter plot of extrinsic calibration results across all six degrees of freedom for the 12~samples. The integer part of each value has been removed for clarity. The manually adjusted red dashed ellipses provide schematic visual references for the spread of LiDAR-based estimates reported in FAST-Calib~\mbox{\cite{11516196}}.}
    \label{fig:extrinsic calibration results}
\end{figure}

In Table~\ref{tab:extrinsic calibration results}, we report the extrinsic parameters and the root mean square error (RMSE) of the registered 3D circle-center residuals. The estimated orientation and translation are consistent with the experimental setup shown in Fig.~\ref{fig:figure 1}(a). The RMSE values show millimeter-level registration residuals, indicating the precision of the circle-center extraction method for both modalities. The small standard deviations indicate acceptable repeatability for close-range use, especially when compared with the sonar's practical range uncertainty\footnote{Although the manufacturer's manual reports a resolution of 1.5~mm, this value is likely derived under ideal conditions assuming perfect sound speed and time resolution, and may degrade significantly in real-world applications.}. Following the presentation style of FAST-Calib~\mbox{\cite{11516196}}, Fig.~\mbox{\ref{fig:extrinsic calibration results}} visualizes our calibration estimates across the 12 samples. The red dashed ellipses schematically indicate the spread of the LiDAR-based estimates reported in that work, providing a qualitative visual reference.

\begin{table}[t]
\centering
\caption{Extrinsic calibration results. Rotation is in degrees, translation and residual in meters.}
\label{tab:extrinsic calibration results}
\begin{tabular}{l@{\hskip 3pt}ccccccc}
\toprule
ID & Yaw & Pitch & Roll & $t_x$ & $t_y$ & $t_z$ & RMSE \\
\midrule
1 & 0.858 & 0.366 & 0.519 & -0.160 & 0.055 & -0.018 & 0.005 \\
2 & 0.411 & -0.487 & -0.073 & -0.151 & 0.033 & -0.007 & 0.003 \\
3 & -0.013 & 0.446 & -0.432 & -0.136 & 0.056 & 0.001 & 0.008 \\
4 & -0.597 & -0.437 & 0.357 & -0.125 & 0.035 & -0.002 & 0.006 \\
5 & 0.189 & -1.168 & 1.510 & -0.133 & 0.008 & 0.006 & 0.012 \\
6 & 1.391 & -0.175 & 0.344 & -0.148 & 0.068 & -0.012 & 0.005 \\
7 & 0.470 & -1.158 & 0.761 & -0.132 & 0.047 & -0.006 & 0.005 \\
8 & 0.826 & -2.049 & 1.568 & -0.130 & 0.015 & 0.002 & 0.006 \\
9 & 0.035 & -1.570 & 0.545 & -0.121 & 0.026 & -0.002 & 0.007 \\
10 & 0.239 & -1.400 & 1.039 & -0.130 & 0.043 & 0.002 & 0.006 \\
11 & -0.912 & -0.897 & 1.417 & -0.097 & 0.054 & 0.005 & 0.004 \\
12 & -0.095 & -1.423 & 1.460 & -0.129 & 0.028 & -0.007 & 0.011 \\
\midrule
Std. & 0.631 & 0.780 & 0.659 & 0.016 & 0.018 & 0.007 & 0.003 \\
\bottomrule
\end{tabular}
\end{table}

\begin{figure}[t]
    \centering
    \includegraphics[width=\linewidth,trim=4bp 4bp 4bp 4bp]{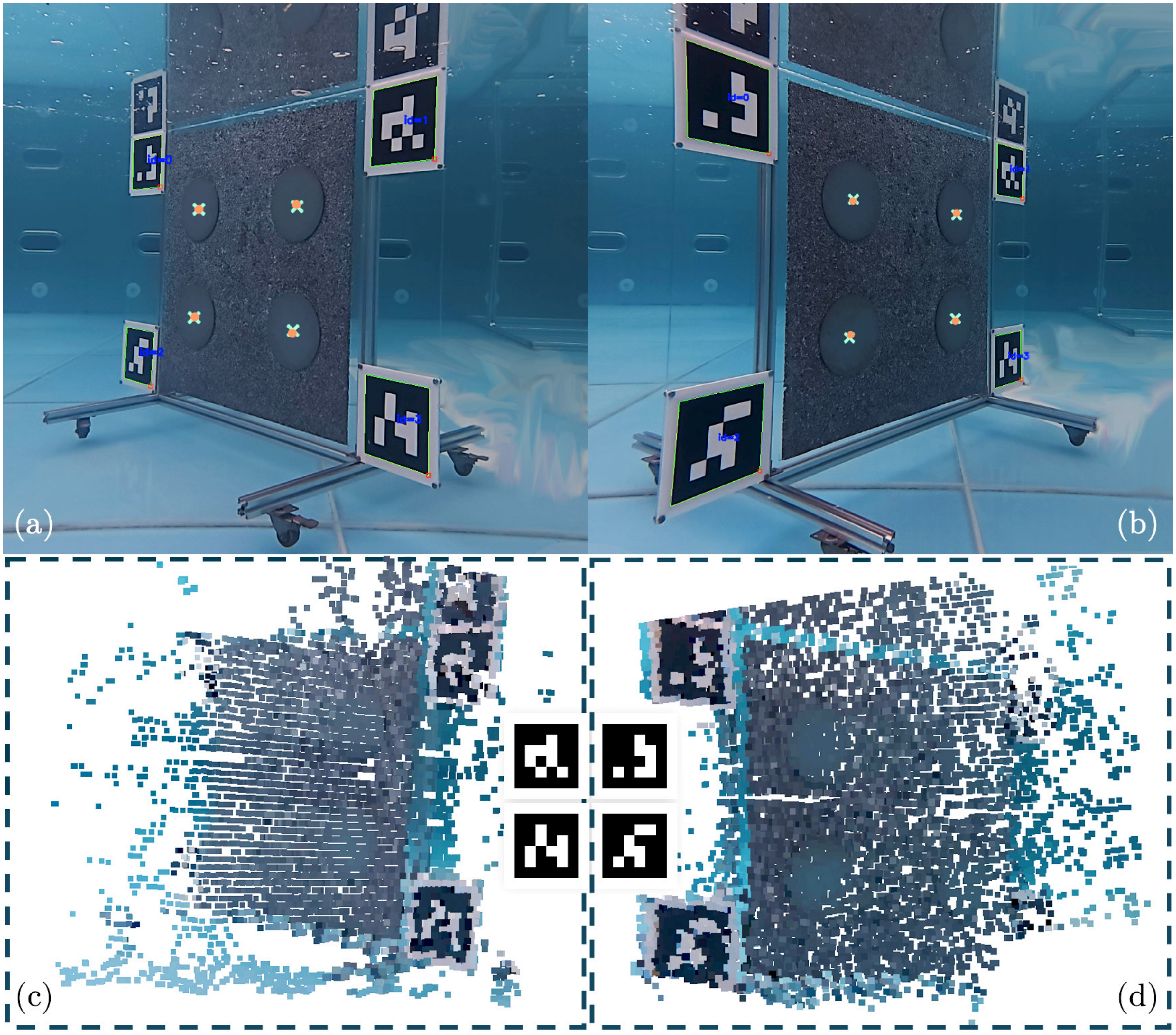}
    \caption{Visualization of projections using the estimated extrinsic parameters. Top: Camera detection results and circle centers found by the sonar, projected onto the camera images. Bottom: Sonar point cloud colorization using the camera images.}
    \label{fig:extrinsic calibration colorization}
\end{figure}

We visualize the reprojection results in Fig.~\ref{fig:extrinsic calibration colorization} to qualitatively illustrate the calibration results. The first row shows the detected fiducial markers, the camera circle-center positions, and the sonar circle-center detections projected onto the camera images using the estimated extrinsics and camera intrinsics. The centers selected by the two modalities overlap well, supporting the effectiveness of the proposed circle-center positioning method for sonar returns. The residuals in the camera images are low (\(\sim\)5~px RMSE) and are not listed separately because they are consistent with the 3D registration residuals reported in Table~\ref{tab:extrinsic calibration results}. The second row shows the point cloud colorization results. All pings in each calibration sample were accumulated, as a single ping is relatively sparse, especially when observing the PLA markers. The points were then filtered using the outlier-rejection method proposed in Sec.~\ref{subsec:outlier_rejection}; otherwise, the large number of outliers would disrupt the ray-tracing process. At close range, the limited FoV of the sonar captures only a portion of the entire calibration board. The markers on the nearer side are visible, providing a basis for comparison. Near the markers, a recessed-like region can be observed, corresponding to the acrylic sheet, which is nearly invisible to sonar. The projected marker regions coincide with protruding sonar returns, providing evidence of accurate extrinsic estimation.

\subsection{Outlier Rejection in Simulations}

\begin{figure}[t]
    \centering
    \includegraphics[width=\linewidth]{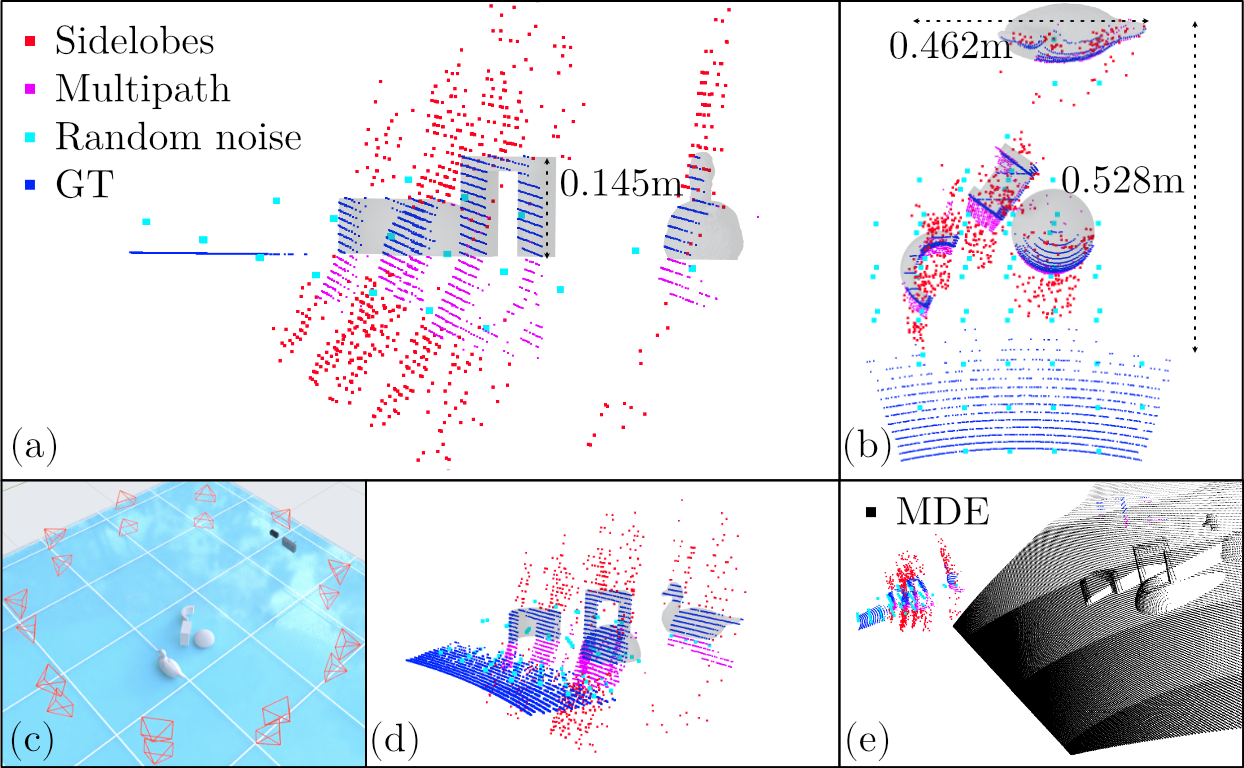}
    \caption{Simulation in Blender. (a) Side view of (d). (b) Top view of (d). (c) Blender scene setup. (d) A sample sonar rendering. (e) Comparison of sonar rendering and MDE. Semi-transparent objects in (a), (b), and (d) indicate the GT geometry.}
    \label{fig:simulation sample}
\end{figure}

We implemented a lightweight simulator to mimic the artifacts we observed from Water Linked Sonar 3D-15. The simulator was developed in Blender and leveraged the implementation of the multipath model proposed in~\cite{wang2025acsim}. Additionally, we simulated sidelobe leakage, clutter modeled as randomly distributed floating points, and flickering object returns. Sidelobe leakage refers to strong reflections leaking across nearby elevation angles while retaining the same range and azimuth angle. Flickering object returns refer to true object returns that may disappear across consecutive pings. We added a camera with the same configuration as the real device. The MDE values were generated by rescaling the true depths with a random nondecreasing mapping function across different views. The scene layout and a sample rendering are shown in Fig.~\ref{fig:simulation sample}, with artifacts labeled in different colors. Fig.~\ref{fig:simulation sample}(e) shows that the MDE values are far from metric scale.
We collected 20 views of the scene as shown in Fig.~\ref{fig:simulation sample}(c), and applied SOR~\cite{RUSU2008927}, ROR~\cite{rusu2011pcl}, and PointCleanNet~\cite{rakotosaona2020pointcleannet} together with the proposed method to the raw measurements for outlier rejection. For the classical methods, we tuned the parameters to achieve better results. For PointCleanNet, we used the default configuration. For the proposed method, we set \(\epsilon=0.01\)~m because the simulated sonar returns are more accurate than the real-world measurements. We additionally evaluate three fitting-stage ablations followed by residual thresholding: L2 isotonic, Affine--Huber, and Affine--RANSAC. The affine variants assume an affine relationship between MDE predictions and ground-truth depth, while L2 isotonic uses a non-robust squared loss.

\begin{figure}[t]
    \centering
    \includegraphics[width=\linewidth,trim=4bp 4bp 4bp 4bp]{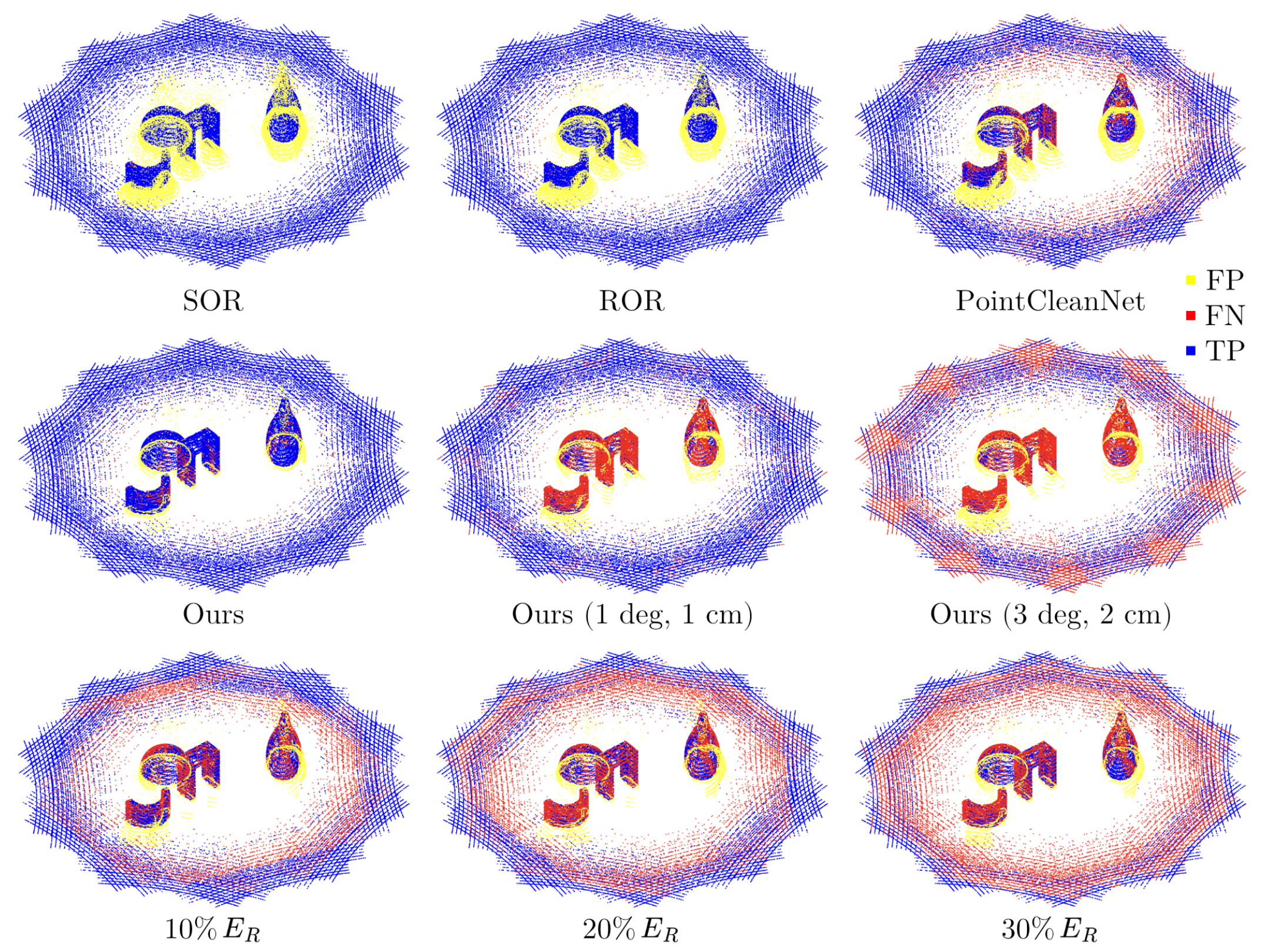}
    \caption{Simulation results for outlier rejection. Based on the ground-truth (GT) labels, retained valid returns (TP), retained outliers (FP), and rejected valid returns (FN) are shown in blue, yellow, and red, respectively.}
    \label{fig:simulation results}
\end{figure}

Fig.~\ref{fig:simulation results} shows the results of single-view outlier rejection aggregated over all 20 views in the world frame. Both SOR and ROR leave clusters of outliers around the objects. These structured outliers can exhibit local point densities similar to those of valid returns, making them difficult to distinguish using neighborhood-based criteria alone.

As shown in Table~\ref{tab:simulation outlier rejection results}, multipath returns are the most challenging artifacts for all three sonar-only methods. Although SOR and ROR reject more than half of the randomly distributed clutter, both reject fewer than 8\% of multipath returns. PointCleanNet improves the multipath rejection rate to 33.86\%. By exploiting the relative depth ordering provided by MDE, our method rejects 83.87\% of multipath returns, 94.70\% of sidelobe returns, and 93.36\% of clutter.

Robust isotonic regression further improves the preservation of valid returns. Given the same visual prior and a residual threshold of 1~cm, our method achieves a recall (R) of 95.86\%, compared with 43.75--75.95\% for the three fitting-stage ablations, while maintaining a precision (P) of 94.77\%. Our method also achieves the highest F-scores at both 1 and 0.5~cm and the lowest Chamfer distance (CD) of 0.9~mm, demonstrating its effectiveness in preserving scene geometry.

\begin{table}[t]
\centering
\caption{Simulation results for outlier rejection.}
\label{tab:simulation outlier rejection results}
\setlength{\tabcolsep}{1.5pt}
\setlength{\aboverulesep}{1pt}
\setlength{\belowrulesep}{1.5pt}
\renewcommand{\arraystretch}{0.96}
\begin{tabular*}{\linewidth}{@{\extracolsep{\fill}}lccrrrcc@{}}
\toprule
 & P & R & \multicolumn{3}{c}{Rejection (\%)$\uparrow$} & $F_{1\mathrm{cm}}/F_{0.5\mathrm{cm}}$ & CD \\
\cmidrule(lr){4-6}
Method & (\%)$\uparrow$ & (\%)$\uparrow$ & \multicolumn{1}{c}{MP} & \multicolumn{1}{c}{SL} & \multicolumn{1}{c}{CL} & (\%)$\uparrow$ & (mm)$\downarrow$ \\
\midrule
SOR~\cite{RUSU2008927} & 72.83 & \textbf{99.18} & 2.98 & 38.33 & 56.95 & 86.15/84.81 & 7.6 \\
ROR~\cite{rusu2011pcl} & 77.45 & 97.51 & 7.64 & 77.80 & 80.84 & 88.81/87.44 & 5.5 \\
PointCleanNet~\cite{rakotosaona2020pointcleannet} & 81.13 & 83.05 & 33.86 & 88.48 & 96.37 & 90.38/88.55 & 4.6 \\
L2 isotonic & 90.85 & 55.73 & 79.62 & 98.57 & \textbf{97.88} & 94.32/89.87 & 3.0 \\
Affine--Huber & 95.39 & 43.75 & \textbf{92.42} & 99.55 & 97.67 & 91.43/85.01 & 6.4 \\
Affine--RANSAC & \textbf{96.76} & 75.95 & 90.89 & \textbf{99.61} & 95.96 & 96.40/93.81 & 4.8 \\
Ours & 94.77 & 95.86 & 83.87 & 94.70 & 93.36 & \textbf{98.44}/\textbf{97.27} & \textbf{0.9} \\
\midrule
Ours ($1^\circ$, 1~cm) & 90.99 & 72.49 & 75.42 & 96.33 & 94.80 & 95.69/93.24 & 1.9 \\
Ours ($3^\circ$, 2~cm) & 85.38 & 44.59 & 73.91 & 95.94 & 94.87 & 89.92/84.24 & 3.7 \\
Ours (\(E_R{=}10\%\)) & 91.83 & 73.62 & 79.17 & 94.10 & 95.96 & 95.17/92.36 & 2.3 \\
Ours (\(E_R{=}20\%\)) & 90.57 & 61.53 & 79.46 & 94.42 & 96.44 & 92.89/89.26 & 3.3 \\
Ours (\(E_R{=}30\%\)) & 89.85 & 52.69 & 81.48 & 93.93 & 96.78 & 89.53/85.11 & 4.9 \\
\bottomrule
\end{tabular*}
\par\smallskip
\raggedright
MP, SL, and CL denote multipath, sidelobe leakage, and clutter.
\end{table}

\begin{figure}[t]
    \centering
    \includegraphics[width=\linewidth]{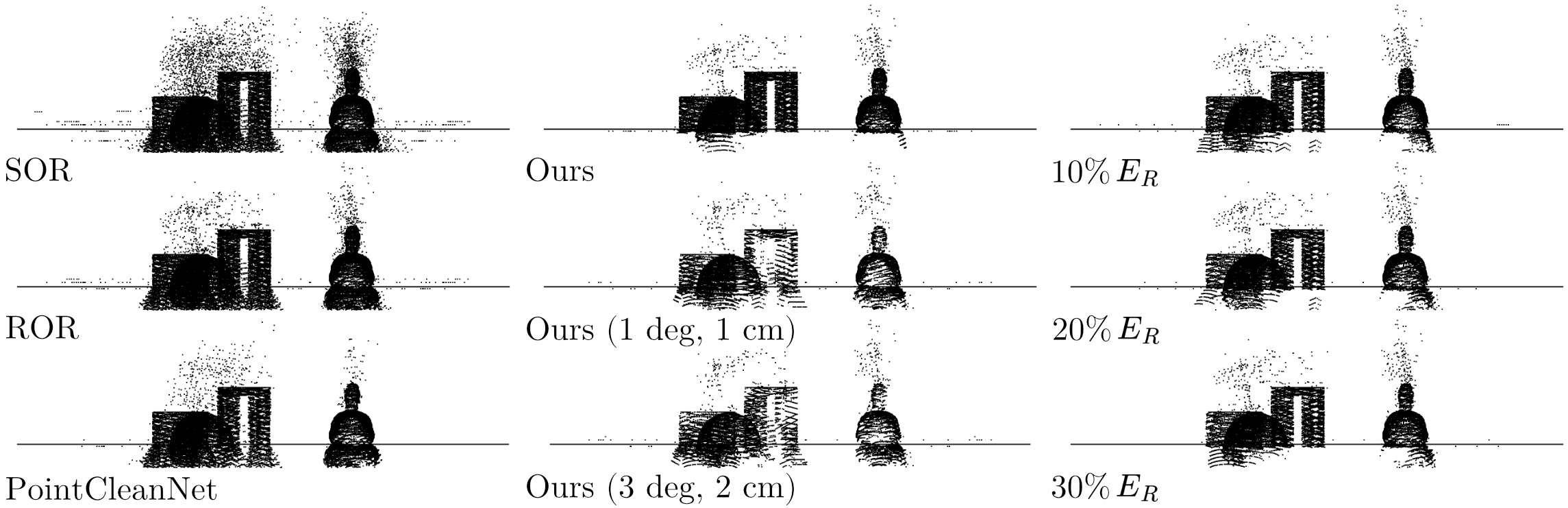}
    \caption{Side view of Fig.~\ref{fig:simulation results}. The points represent the aggregated TP and FP, i.e., the outputs of different methods.}
    \label{fig:simulation results side}
\end{figure}

\begin{figure*}[!t]
    \centering
    \includegraphics[width=0.95\linewidth]{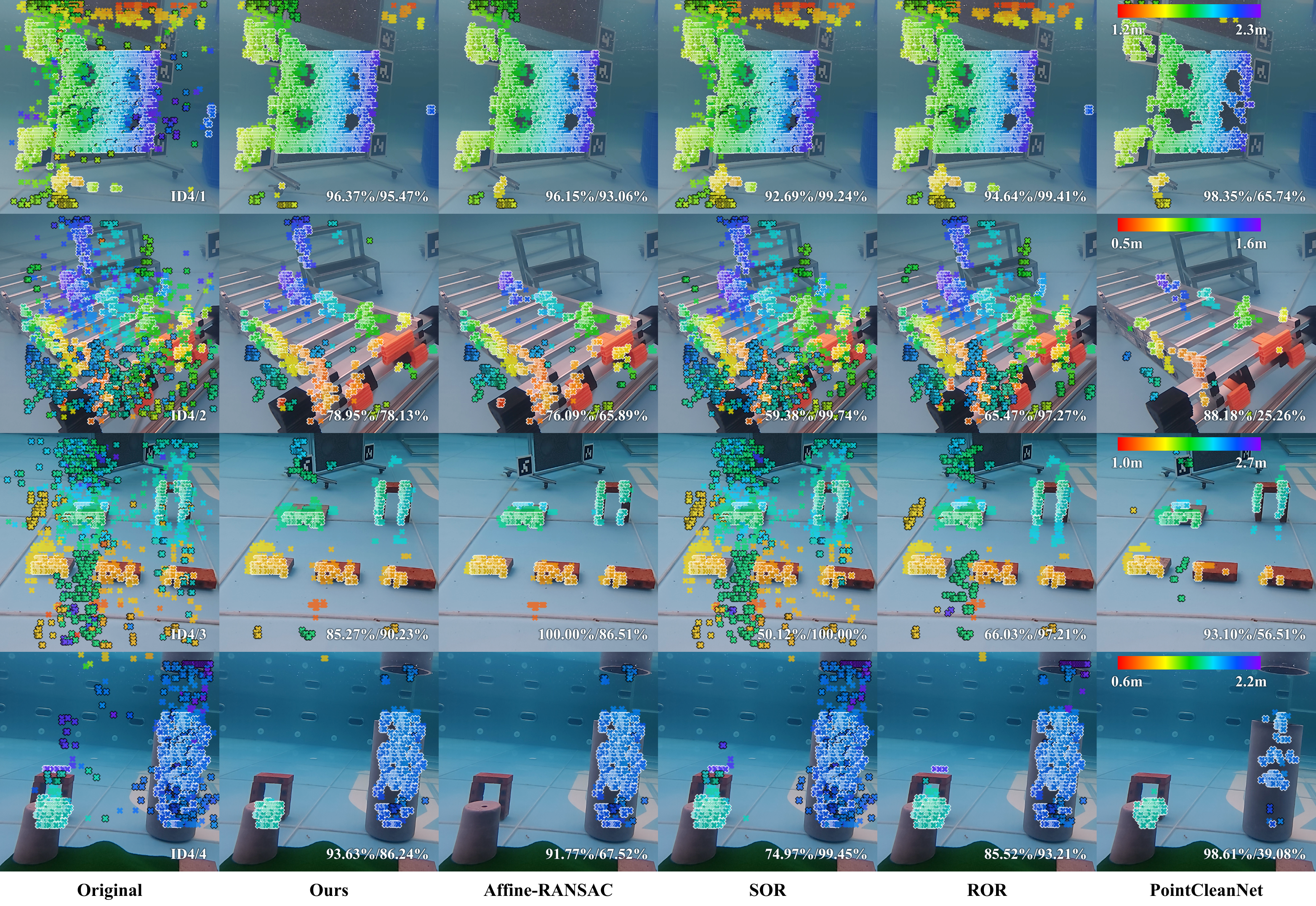}
    \caption{Comparison of different methods for outlier rejection in real-world tests. Each row shows a single sonar ping from one pool scene and the returns retained by our method, Affine--RANSAC, SOR~\cite{RUSU2008927}, ROR~\cite{rusu2011pcl}, and PointCleanNet~\cite{rakotosaona2020pointcleannet}. Marker color encodes range on a shared scale within each row. Black outlines indicate likely outliers, white outlines indicate likely valid returns, and markers without outlines indicate uncertain returns. The percentages at the lower right of each result panel give precision and recall (P/R), excluding uncertain returns.}
    \label{fig:outlier_rejection_comparison}
\end{figure*}

\begin{figure}[!t]
    \centering
    \includegraphics[width=\linewidth]{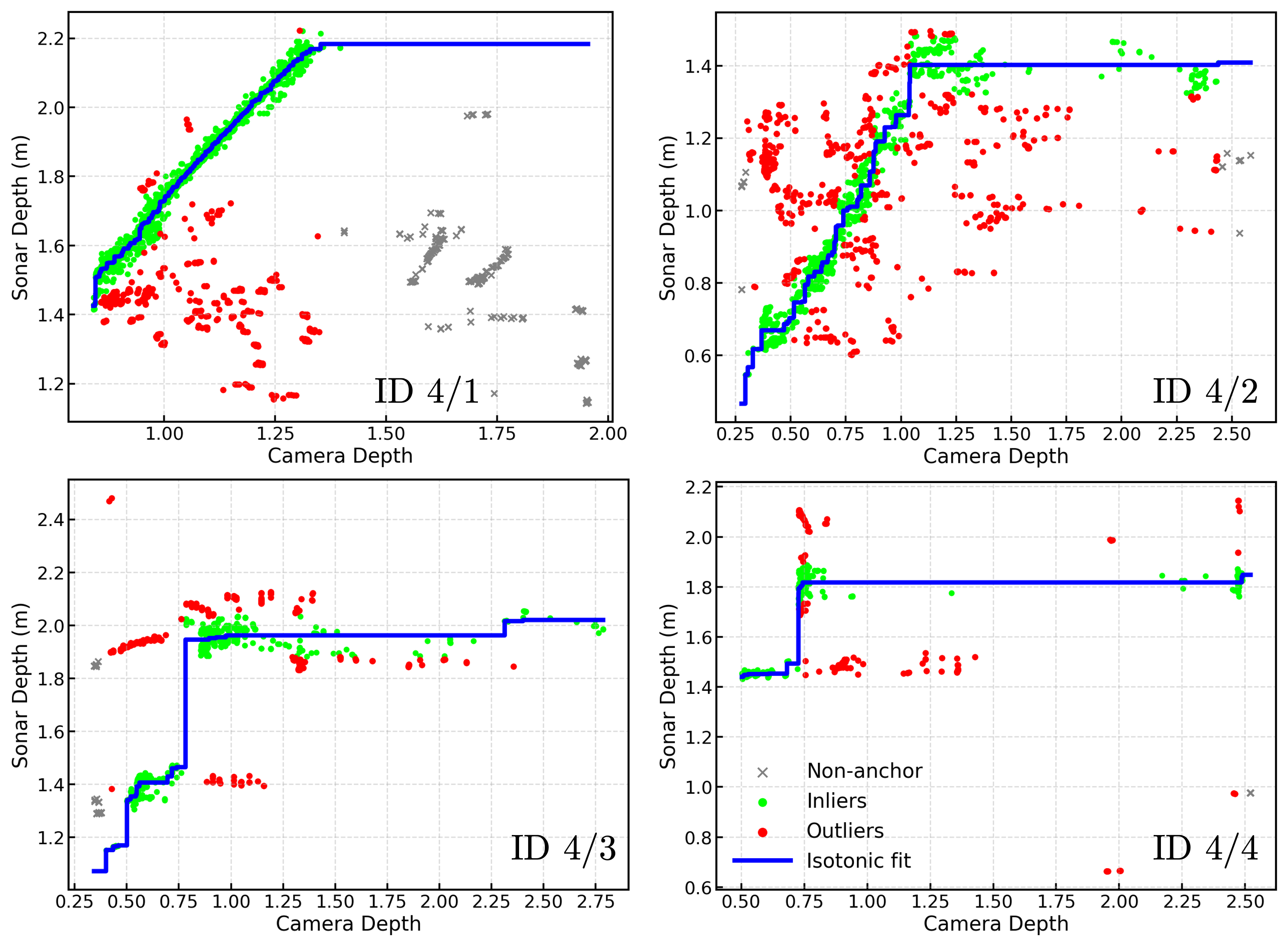}
    \caption{Isotonic fitting results in pool tests. Sonar depth is represented in the camera frame, and camera depth denotes the MDE output.}
    \label{fig:outlier_rejection_isotonic_fit}
\end{figure}

To evaluate the sensitivity to sonar-camera extrinsic errors, we manually perturbed the GT extrinsic parameters. Taking (1~deg, 1~cm) as an example, we added 1~deg perturbations to the viewing direction and roll angle, and added 1~cm perturbations to each component of \(\mathbf{t}\), representing moderate calibration errors. We further applied (3~deg, 2~cm) to simulate severe calibration errors. The results are included in Fig.~\ref{fig:simulation results} and Table~\ref{tab:simulation outlier rejection results}. Our method still achieves high scores under extrinsic errors. However, the recall drops rapidly. This is expected for a geometry-aware method under inaccurate extrinsics.

To evaluate the sensitivity to MDE order errors, i.e., violations of Assumption~\ref{assump:mde_monotonicity}, we conducted experiments under different pairwise depth-order error rates \(E_R\). Taking 10\% \(E_R\) as an example, we reverse the depth ordering within a continuous depth range in the MDE, resulting in 10\% pairwise discordant relationships compared with the original MDE ordering for each view. The results are reported in Fig.~\ref{fig:simulation results} and Table~\ref{tab:simulation outlier rejection results}. Our method still maintains strong performance under substantial MDE order errors. The rapid decrease in recall is expected, as some inlier measurements are inevitably rejected due to inconsistencies with the corrupted relative depth ordering.

We provide the side view of Fig.~\ref{fig:simulation results} in Fig.~\ref{fig:simulation results side}. The horizontal line represents the floor. Points below the floor are induced by multipath or sidelobe reflections. The side view further demonstrates the effectiveness of our method in rejecting structured outliers. The recall decrease under extrinsic and MDE order errors mainly results in sparser observations, while the underlying geometry is preserved.

\subsection{Outlier Rejection in Pool Tests}

We collected four samples from different scenes, denoted by ID~4/\{1,2,3,4\}. Each sample consists of one sonar ping and one camera image. The MDE values were generated by \href{https://huggingface.co/depth-anything/DA3MONO-LARGE}{DA3MONO-LARGE} from Depth Anything V3~\cite{lin2025depth}. The MDE values differ substantially from metric measurements as shown in Fig.~\ref{fig:figure 1}(b). We compared our method with SOR, ROR, PointCleanNet, and an Affine--RANSAC fitting-stage ablation of our pipeline. For ROR, we tuned the parameters to achieve better results. For PointCleanNet, we used the default configuration. Our method and the Affine--RANSAC ablation share the calibrated sonar--camera transform, inputs, and residual threshold \mbox{\(\epsilon=0.08\)}~m, chosen to account for sonar measurement uncertainty.

For the quantitative comparison in Fig.~\ref{fig:outlier_rejection_comparison}, we evaluated all methods on the same manually labeled subset of sonar returns. With all four scenes weighted equally, our method averaged 88.55\% precision and 87.52\% recall. In every scene, it achieved higher precision than SOR and ROR and higher recall than Affine--RANSAC and PointCleanNet. In ID~4/3, our method rejected 211 of the 237 labeled outliers below the estimated pool floor (89.03\%), compared with 134 (56.54\%) for ROR. In ID~4/4, our method preserved 99 of the 135 returns labeled as valid on the nearer cylinder (73.33\%), while Affine--RANSAC preserved none. Across the entire scene, our method achieved 93.63\% precision and more than twice the recall of PointCleanNet (86.24\% vs.\ 39.08\%).

Fig.~\ref{fig:outlier_rejection_isotonic_fit} shows the isotonic fitting results for different scenes. It can be observed that different scenes exhibit highly distinct distributions between MDE and sonar points. Despite these variations, our method remains effective in selecting inliers across all cases.

Structured returns that remain consistent with the available depth ordering may persist, particularly when farther scene regions provide no sonar anchors to constrain the fit. This is a limitation of the single-view formulation; improving rejection in such cases is left for future work.

\subsection{Time Cost}
We ran the algorithms on an Apple M4 with 24~GB of memory using Python~3.11, except that MDE inference was run on a workstation with an Intel Xeon Gold 5318H processor and NVIDIA A100 GPU. The average runtimes for calibration and isotonic regression were \(\sim\)0.88~s and \(\sim\)0.13~s. MDE inference took \(\sim\)0.26~s. Because calibration is performed only once at the start of an experiment, the relevant per-sample cost consists of MDE inference and isotonic regression, indicating potential for near-real-time deployment with subsampling and optimized implementation.

\section{Conclusion}

This letter presented a novel single-view outlier-rejection method for 3D imaging sonar by leveraging MDE predictions generated from a single RGB image via a pretrained model. An automatic, fast, and accurate sonar-camera extrinsic calibration pipeline was proposed to align the cross-modal observations. The non-metric MDE results were then exploited as scene priors to reject outliers within noisy metric sonar measurements. Simulations and real-world pool tests validated the effectiveness of the proposed framework and its superiority over single-modality baselines. Future work will explore replacing the hard-decision constraint with a soft-decision formulation and incorporating multi-view observations over a temporal window to identify an inlier set optimal under a probabilistic consistency criterion.

\bibliographystyle{IEEEtran}
\begingroup\let\,\relax\bibliography{ref}\endgroup

\end{document}